\pdfoutput=1
\documentclass[11pt]{article}
\PassOptionsToPackage{hyperfootnotes=false}{hyperref}
\usepackage[preprint]{acl}
\usepackage{times}
\usepackage{multirow}
\usepackage{amsmath}
\usepackage{booktabs}
\usepackage{latexsym}
\usepackage[T1]{fontenc}
\usepackage[utf8]{inputenc}
\usepackage{microtype}
\usepackage{inconsolata}
\usepackage{graphicx}
\usepackage{bm}
\usepackage{fontawesome5}

\newcommand{\Echo}{\texttt{EchoCUA}}
\newcommand{\EchoTree}{\texttt{EchoTree}}
\newcommand{\EchoWait}{\texttt{EchoWait}}
\newcommand{\Stabilizer}{\texttt{Stabilizer}}
\newcommand{\Wait}[1]{\texttt{Wait$#1$}}
\newcommand{\SSSD}{\texttt{SSSD}}
\newcommand{\SD}{\texttt{SD}}
\newcommand{\PF}{\texttt{PF}}
\newcommand{\AR}{\texttt{AR}}

\title{EchoCUA: Accelerating Computer-Use Agents with Lossless Speculation on Tokens and Screenshots}

\author{
  Xiangru Jian\thanks{Equal contribution.} \quad
  Zhiang Wu\footnotemark[1] \quad
  Lingwei Gu\footnotemark[1] \quad
  Wei Pang \quad
  Jimmy Lin \quad
  Hong Zhang \\
  University of Waterloo \\
  {\small\texttt{\{xiangru.jian, zhiang.wu, lingwei.gu, w3pang, jimmylin, hong.zhang\}@uwaterloo.ca}} \\[2pt]
  {\normalsize\faGlobe\ \textbf{Project page:} \href{https://echocua.github.io}{\texttt{echocua.github.io}} \quad
   \faGithub\ \textbf{Code:} \href{https://github.com/Edward-JianQAQ/Echo_CUA}{\texttt{github.com/Edward-JianQAQ/Echo\_CUA}}}
}

\begin{document}
\maketitle
\addtocontents{toc}{\protect\setcounter{tocdepth}{-1}}%
\begin{abstract}
Computer-use agents (CUAs) alternate between multimodal LLM calls and post-action waits for the graphical interface to update.
Existing CUAs generate repetitive outputs during decoding and rely on fixed post-action delays, making them inefficient and leaving the GPU underutilized.
To address these bottlenecks, we introduce \Echo, a lossless acceleration system that reuses earlier responses to speed up decoding and repurposes post-action waits for speculative inference.
During decoding, \Echo\ merges candidate continuations retrieved from earlier responses with those from a lightweight draft model into a speculation tree verified in one pass.
After each action, \Echo\ uses an adaptive visual stabilizer to detect when the interface has updated, while speculatively launching inference on candidate screenshots.
Experiments on OSWorld and MobileWorld show that \Echo\ achieves a 1.55$\times$--3.09$\times$ decoding speedup and reduces end-to-end task time by 39.7\%--53.8\% over the autoregressive baseline while preserving the task success rate.
\end{abstract}

\section{Introduction}
\label{sec:intro}

\begin{figure}[t]
  \centering
  \includegraphics[width=\columnwidth]{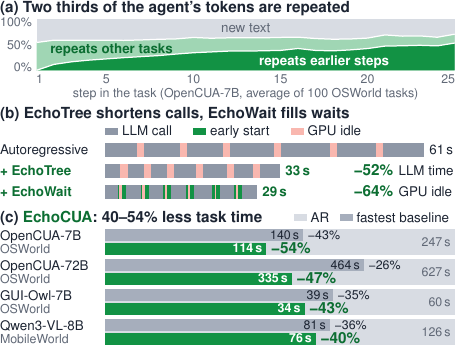}
  \caption{\textbf{(a)} Repeated tokens (Appendix~\ref{sec:app-repetition}). \textbf{(b)} One OSWorld task, same seven steps in all runs. \textbf{(c)} Average time and savings over autoregressive decoding (\AR).}
  \label{fig:headline}
\end{figure}

Most computer-use agents (CUAs) automate desktop and mobile tasks by reading screenshots and performing direct graphical user interface (GUI) actions. At each step, a CUA calls a multimodal large language model (MLLM) to inspect the current screen and interaction history and to reason about the next move, executes the action, and waits for the GUI to update before taking the next screenshot. Although recent CUAs can complete complex real-world workflows, these slow MLLM calls and post-action waits across multiple steps make end-to-end latency a major barrier to daily use~\citep{osworld,pastforward,agentx,nayak2025uivision,feizi2026grounding,DBLP:journals/corr/osworld-human}. A CUA can easily take several minutes to finish a routine task, especially when hosted on constrained hardware, such as one RTX 3090.

Two inefficiencies in current CUA pipelines account for most of the end-to-end latency.
\textbf{First}, \emph{although CUA responses are highly repetitive, standard pipelines still generate each one from scratch.}
Since an agent writes structured reasoning before every action~\citep{yao2023react}, the repetition arises in two ways~\citep{DBLP:conf/nips/suffixdecoding,pastforward,ChenHYY26}: within a task, the model often restates the user goal, unchanged UI elements, and multi-step plans; across tasks, it reuses common phrasing and action calls such as coordinate clicks and text entry.
Both forms of repetition are prevalent. On OSWorld, 41\% of the tokens generated by OpenCUA-7B~\citep{opencua} are repeated from its earlier responses in the same task, and 49\% from its responses in other tasks, jointly covering two-thirds of all tokens (Figure~\ref{fig:headline}(a); Appendix~\ref{sec:app-repetition}).

Speculative decoding~\citep{leviathan2023speculative,DBLP:journals/corr/chen23acce} can turn this repetition into draft tokens, which the LLM verifies in one forward pass without changing its output.
However, the two main families of existing drafters each serve only one kind of repetition well.
Drafters prepared offline, including trained draft heads such as EAGLE~\citep{li-etal-2024-eagle,li2024eagle} and Medusa~\citep{DBLP:conf/icml/medusa}, prebuilt datastores such as REST~\citep{he-etal-2024-rest}, HD~\citep{cho-etal-2025-lossless}, and SSSD~\citep{DBLP:conf/acl/sssd}, and hybrids of both~\citep{DBLP:conf/acl/HuWZZLCZ25,DBLP:conf/acl/Quan0HJ0W25}, rely on offline knowledge and the current prompt, which condenses prior responses and retains just 18\% of OpenCUA-7B's intra-task repetition.
Output-caching drafters, such as SuffixDecoding~\citep{DBLP:conf/nips/suffixdecoding} and PastForward~\citep{pastforward}, retain full prior responses to capture intra-task repetition, but they yield limited gains early in a task and barely utilize cross-task repetition when familiar phrasing carries new content.
As a result, neither family dominates throughout a task (Appendix~\ref{sec:app-sssd-sd}): SSSD is up to 28\% faster than SuffixDecoding in early steps, yet up to 14.5\% slower in later steps.

\textbf{Second}, \emph{existing CUAs use a fixed delay at each step, which misaligns inference timing and leaves the GPU idle.}
Since GUI updates vary widely in duration, a fixed delay is inherently mismatched to actual transition times. When the delay is too short, the agent captures a transitional screenshot that degrades task success; when it is too long, it adds unnecessary latency.
Moreover, the GPU sits idle throughout the delay instead of performing useful computation. This idle time takes up a larger fraction of execution time under speculative decoding, which shortens each MLLM call but not the delay (Figure~\ref{fig:headline}(b)). In this setting, even a 3\,s delay leaves the GPU idle for more than 40\% of execution time (Table~\ref{tab:wait}), and OpenCUA's default delay is 5\,s.
An effective pipeline must therefore dynamically match the delay to each GUI transition, releasing a screenshot only once the screen has settled, and keep the GPU busy during that delay.

\begin{figure*}[t]
  \centering
  \includegraphics[width=\textwidth]{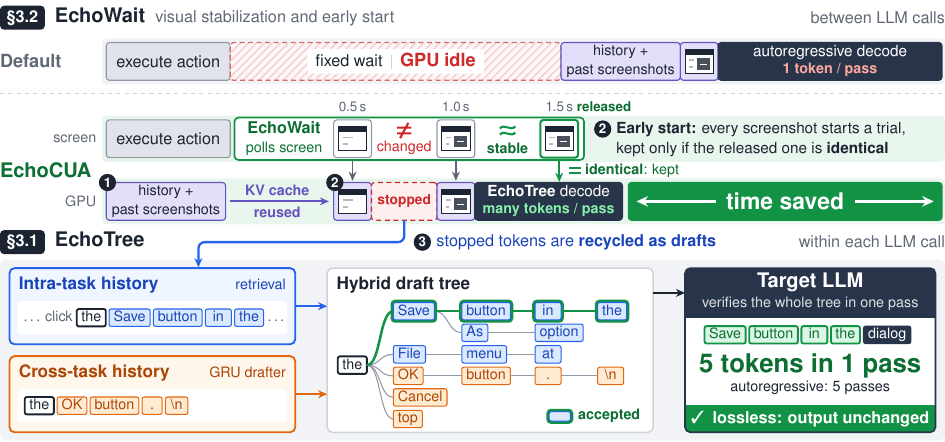}
  \caption{Overview of \Echo. Top: between MLLM calls, \EchoWait\ polls the screen, starts inference early, and recycles stopped trials. Bottom: within each call, \EchoTree\ merges intra-task and cross-task drafts into one tree.}
  \label{fig:echotree-pipeline}
\end{figure*}

We present \Echo, an acceleration system that addresses both inefficiencies through two mechanisms (Figure~\ref{fig:echotree-pipeline}).
The first, \EchoTree, is a speculative decoder that leverages two drafting sources simultaneously, adding minimal drafting overhead.
To exploit intra-task repetition, \EchoTree\ indexes all prior responses from the ongoing run and directly retrieves matching continuations.
To capture cross-task repetition, it employs a lightweight drafter trained offline on CUA trajectories from other tasks to propose common phrasing.
Since CUAs are frequently fine-tuned and updated, our drafter takes tokens as input rather than the LLM hidden states used by EAGLE and Medusa, keeping it lightweight and easy to maintain as CUAs evolve.
However, combining drafts from both sources requires balancing speculation gains against verification overhead, as naively concatenating continuations can incur excessive verification costs.
To manage this trade-off, \EchoTree\ allocates positions for both sources within a 15-token draft tree, which is verified in one forward pass~\citep{miao2024specinfer}.

The second, \EchoWait, replaces the fixed wait policy with a \emph{visual stabilizer} and an \emph{early-start mechanism}.
To address misaligned inference timing, the stabilizer polls the screen at short intervals and stops once two consecutive screenshots are nearly identical, so the CUA waits long enough for the GUI to settle while avoiding unnecessary delays.
However, confirming stability still requires waiting for a nearly identical screenshot at the next poll, leaving the GPU idle in the meantime.
To exploit this idle time, the early-start mechanism speculatively initiates the next LLM call as soon as each screenshot is captured.
If the next poll captures an identical screenshot, the running call simply continues, saving the confirmation time; otherwise, \EchoWait\ cancels the running trial and restarts on the newer screenshot.
To keep these speculative trials lightweight, \EchoWait\ prefills their shared prefix, including history and earlier screenshots, while the CUA executes an action, so that each trial prefills only a new screenshot.

\EchoTree\ and \EchoWait\ complement each other along three dimensions: when they act (within vs.\ between LLM calls), what they speculate on (decoding vs.\ inference timing), and what they draw on (text the agent has written vs.\ screens it has captured), so their accelerations add up. On a representative OSWorld task, with the same seven steps and about 2,300 tokens in each run, \EchoTree\ cuts LLM time by 52\%, \EchoWait\ cuts GPU idle time by 64\%, and together they more than halve task time, from 61\,s to 29\,s (Figure~\ref{fig:headline}(b)). They are also synergistic: \emph{the tokens generated in a canceled early-start trial are not deleted but become} \EchoTree\ \emph{drafts for the restarted call.}
Both mechanisms are lossless with respect to a settled screenshot, since \EchoTree\ accepts a draft token only if it matches the CUA's output and \EchoWait\ keeps a trial only if its screenshot matches the settled one.

We evaluate \Echo\ across multiple CUAs on OSWorld~\citep{osworld} and MobileWorld~\citep{DBLP:conf/acl/KongZYGLTCZZCLH26}.
In end-to-end execution on desktop agents (Figure~\ref{fig:headline}(c)), where baselines use a fixed 1\,s post-action wait, \Echo\ cuts average task time by 43.3--53.8\% over autoregressive decoding and by 12.1--27.8\% over the fastest speculative decoding baseline, while maintaining comparable task success.
In trajectory replay on desktop agents, \EchoTree\ decodes 1.55$\times$--2.44$\times$ as fast as autoregressive decoding.
Across different hosting conditions, \EchoWait\ reduces GPU idle rates by 41.1--81.3\% and average task time by 3.3--38.8\% compared with controlled fixed-wait baselines.
Our evaluation confirms that \Echo's gains extend to mobile agents on MobileWorld.

\section{Background and Related Work}
\label{sec:background-related}
\noindent{\bf CUAs.}
We refer to the record of a single run of a CUA on a single task as a \emph{trajectory}: a sequence of steps, each comprising a screenshot, the MLLM's response, and the executed action~\cite{jian2026cuasuitemassivehumanannotatedvideo}. At each step, the MLLM prefills a multimodal prompt and then generates its reasoning, followed by an action. Because accumulated screenshots quickly lengthen this prompt, most CUAs keep only a condensed record of earlier steps to save context~\cite[e.g.,][]{yang2026stateactprogramstatepixels}.

\noindent{\bf Speculative Decoding.}
Autoregressive decoding generates only one token per forward pass, yet a single pass can verify multiple tokens at roughly the same cost.
Speculative decoding~\cite{leviathan2023speculative,DBLP:journals/corr/chen23acce,xia-etal-2024-unlocking} exploits this asymmetry: a lightweight drafter proposes a candidate token sequence, and the LLM accepts the longest prefix that matches its own output.
SpecInfer~\citep{miao2024specinfer} merges multiple candidates into a speculation tree, so common prefixes are verified only once.

\noindent{\bf Accelerating CUAs.}
CUA-specific methods that prune visual tokens, compress KV caches, or compile trajectories into programs either target only prefill or alter model outputs and agent policies (Appendix~\ref{sec:app-related}). Closer to our setting, recent systems apply lossless speculation to agents through prefix caching with $n$-gram drafting for text agents~\cite{agentx}, same-task history retrieval for batched text agents~\cite{wang-etal-2026-agentspec}, or action-level speculation~\cite{speculativeactions}. Most closely related to our work, PastForward~\cite{pastforward} speculates across both decoding and GUI waits, matching model hidden states to retrieve prior tokens and starting next-step inference on screenshots predicted from past GUI transitions. In contrast, \Echo\ avoids hidden-state hooks and screenshot prediction by using intra-task and cross-task text drafting with adaptive visual stabilization and early-start token recycling.

\section{\Echo}
\label{sec:design}

\Echo\ consists of a speculative decoding method called \EchoTree\ (Section~\ref{sec:echo}) and a wait-time optimization mechanism called \EchoWait\ (Section~\ref{sec:early-start}). Figure~\ref{fig:echotree-pipeline} illustrates how both mechanisms work together across each CUA step.

\subsection{\EchoTree}
\label{sec:echo}
At each decoding step, \EchoTree\ drafts candidate tokens from both the current trajectory and prior tasks, merges them into one speculation tree, and verifies them in a single forward pass.

\noindent{\bf Drafting from Intra-task History.}
For the current trajectory, \EchoTree\ indexes all earlier responses in the run and the committed prefix of the current response. Taking the last committed token as the \emph{anchor}, it finds earlier occurrences of that token, keeps the 64 with the longest match length (how many preceding tokens match the current context, up to 32), and takes the tokens that followed them as candidate continuations. These continuations form a prefix tree rooted at the anchor, often far larger than the 15-node draft budget. Using acceptance rates per depth and match length, measured offline on the model's own trajectories from other tasks (Section~\ref{sec:setup}), \EchoTree\ keeps the 15 tokens most likely to be accepted~\citep[see also][]{wang-etal-2025-opt} as the intra-task \emph{candidate speculation tree}. Because the index lives outside the prompt, it keeps full earlier responses even when the prompt condenses them, without increasing prompt length.

\noindent{\bf Drafting from Cross-task History.}
\EchoTree\ trains a small next-token predictor offline on the model's own trajectories from other tasks (Section~\ref{sec:setup}). In our desktop setup, it is a two-layer, 81M-parameter Gated Recurrent Unit (GRU). At each decoding step, the GRU reads the last 64 committed tokens of the current response and predicts a four-token continuation chain along with 64 ranked choices for the first token.

\noindent{\bf Hybrid Speculation.}
The two kinds of history call for different drafters. Intra-task history appears only at runtime and is often repeated almost verbatim, so training-free retrieval reuses it exactly as soon as it is generated.
Cross-task history is available offline and shares mainly phrasing and action patterns, so the GRU drafter learns these patterns and generalizes them to new tasks. It thus covers the first steps of a task and new phases with unfamiliar GUI state, where intra-task history is still sparse. To combine both draft sources within the 15-node draft budget, \EchoTree\ constructs a single \emph{hybrid speculation tree} rooted at the anchor in four priority-ordered stages, merging shared branches whenever two candidates have the same parent and token: (1) up to the first 8 nodes from the intra-task candidate speculation tree in breadth-first order; (2) the four-token chain proposed by the GRU drafter, attached to the root; (3) remaining intra-task candidate nodes whose parents were retained in the tree; and (4) ranked alternative first tokens from the GRU drafter as children of the root to fill any remaining capacity.
Once the tree is built, the target CUA verifies its 15 draft nodes together with the root token in one 16-position forward pass via standard tree-based verification~\cite{miao2024specinfer}, switching to a shorter draft or ordinary decoding only near output or context limits.

\subsection{\EchoWait}
\label{sec:early-start}
Between MLLM calls, \EchoWait\ replaces the fixed post-action delay with adaptive visual stabilization, which releases the next screenshot as soon as the screen settles. During the wait that remains, it keeps the GPU busy with work that pays off even if the screen keeps changing: it prefills the prompt prefix shared by all later runs, starts inference early on each candidate screenshot and keeps that run if the same screenshot is released, and otherwise recycles the canceled run's tokens as \EchoTree\ drafts for the restarted run (details in Appendix~\ref{sec:app-echowait}).

\noindent{\bf Adaptive Visual Stabilization.}
Adaptive visual stabilization tailors the post-action wait to each GUI transition without any auxiliary model. After an action executes, \EchoWait\ polls the screen every 0.5\,s and compares consecutive screenshots, considering the screen stable once at most 2,000 pixels differ between them. When larger visual changes persist, it updates its reference screenshot and continues polling, avoiding both premature captures during slow transitions and unnecessary waiting after fast updates.

\noindent{\bf Speculative Early Inference.}
Even with adaptive polling, some wait time always remains while the action executes and the next poll checks whether the screen is stable. Instead of leaving the GPU idle during these two intervals, \EchoWait\ starts preparing the next MLLM call while the action is still running: it prefills the context cache with the known prompt prefix from earlier steps, so any later run only needs to encode a new screenshot. Once polling begins, \EchoWait\ immediately starts an inference trial for the next action on each captured candidate screenshot. Whenever a poll captures an unstable screen, \EchoWait\ cancels the running trial and restarts it on the newer screenshot. When a poll confirms screen stability, polling stops, and the current trial is kept only if the newer screenshot is strictly identical to the previous one.

\noindent{\bf Draft Recycling.}
Canceling a speculative trial does not waste the tokens it already generated, because consecutive screenshots during a GUI update usually share most of the screen and prompt similar reasoning. \EchoWait\ therefore saves tokens of the most recently canceled trial and hands them to \EchoTree\ for the restarted run. While the verified prefix on the new screenshot still matches the canceled run, \EchoTree\ proposes the remaining saved tokens directly as a continuation chain, and once the prefix diverges, it still keeps those tokens in its intra-task index for retrieval.

\smallskip
Taken together, \EchoWait\ uses visual similarity to decide when to stop waiting, but exact prompt equality to decide what to reuse: a trial is kept only if it ran on the released screenshot, and any other trial contributes its tokens only as drafts that the model verifies. The GPU thus works through the post-action wait while the model's output for the released screenshot stays unchanged.

\section{Experimental Setup}
\label{sec:exp-setup}
\label{sec:setup}

We evaluate \Echo\ across diverse desktop and mobile CUA systems on NVIDIA L40S, A100, and RTX~3090 GPUs.
Our speculative decoder \EchoTree\ runs inside the MLLM serving engine, while \EchoWait\ operates in the agent loop.

\noindent{\bf Models and Benchmarks.}
For desktop agents, we evaluate six representative systems on OSWorld~\citep{osworld}: OpenCUA-7B, OpenCUA-32B, and OpenCUA-72B~\citep{opencua}, GUI-Owl-7B~\citep{DBLP:journals/corr/mobile-agent-v3}, EvoCUA-8B~\citep{DBLP:journals/corr/evocua}, and UI-TARS-1.5-7B~\citep{DBLP:journals/corr/ui-tars}.
We focus primarily on 7B--8B models suited for low-resource, single-GPU deployment, while including OpenCUA-32B and OpenCUA-72B to evaluate scaling to larger models.
We use offline trajectories of 261 OSWorld tasks to determine the acceptance rates per depth and match length used by candidate speculation tree construction and to train the GRU drafter. We reserve 100 disjoint tasks, denoted by OSWorld-100, as our test set.

For mobile agents, we evaluate two 8B mobile CUAs on MobileWorld~\citep{DBLP:conf/acl/KongZYGLTCZZCLH26}: MemGUI-8B-SFT~\citep{DBLP:journals/corr/MemGUI} and Qwen3-VL-8B-Instruct~\citep{DBLP:journals/corr/qwen3-vl}.
We use the 117 GUI-only tasks from MobileWorld with two-fold cross-validation: we split them into two folds, build the offline components (acceptance rates, GRU drafter, and \SSSD\ datastore) on one fold, evaluate on the other, and then swap the two folds.
Every task is thus evaluated with components built without it, and all MobileWorld results cover both folds.

\noindent{\bf Baselines.}
For decoding, we compare \EchoTree\ against standard autoregressive decoding (\AR) and two state-of-the-art LLM-agnostic speculative decoders: \SSSD~\citep{DBLP:conf/acl/sssd}, equipped with a datastore built from the model's own trajectories of the same 261 offline OSWorld tasks, and SuffixDecoding (\SD)~\citep{DBLP:conf/nips/suffixdecoding}.
Both \SSSD\ and \SD\ draft up to 15 tokens per verification pass, matching \EchoTree.
We also compare against the most recent work PastForward (\PF)~\cite{pastforward} on efficient CUA serving.

\noindent{\bf Evaluation Protocols and Metrics.}
As \Echo\ accelerates CUA pipelines both within each MLLM call (\EchoTree) and during the intervals between calls (\EchoWait), we adopt two complementary evaluation protocols.
\emph{End-to-end execution} runs live CUA systems under real GUI transitions to evaluate overall efficiency, task completion, and the gains from \EchoWait\ during GUI updates.
Following CUA convention, we report \emph{average task time}, \emph{per-step latency}, \emph{steps per task}, and \emph{success rate}.
Average task time captures the overall end-to-end speedup of \Echo, while per-step latency isolates step-level speedup, as different systems may require different numbers of steps per task.
Each end-to-end execution session faces varying host and network conditions, so absolute times can differ for the same system across tables; we compare systems within each table, where the results are obtained in the same batch of experiments.

However, end-to-end execution alone cannot cleanly isolate \EchoTree's decoding speedup.
We therefore also consider \emph{trajectory replay}, feeding all decoders the exact multimodal prompts from a single pre-recorded \AR\ trajectory, as in prior work~\citep{miao2024specinfer,DBLP:conf/acl/sssd,DBLP:journals/tmlr/HuangQDXW26,luo2026agentix,zhao2026tracespec}.
Following speculative decoding convention, we measure \emph{throughput} (output tokens per second) and \emph{average accepted tokens} to isolate \EchoTree's decoding gains.

Although \EchoTree\ is lossless by design---the target CUA accepts a draft token only if it matches its own output---runtime non-determinism (e.g., changes in floating-point reduction order from compiler kernel autotuning across startups) can still flip near-tied token choices and subsequently alter generated actions~\citep{gond2026llm42}, causing even two \AR\ runs on identical prompts to diverge. To verify losslessness in practice against this deployment-time variance, we measure \emph{divergence rate} and \emph{same-action rate} for \EchoTree\ against \AR, alongside \AR\ against itself as a baseline in Table~\ref{tab:fidelity}. Appendix~\ref{sec:app-setup} details the protocols and metrics.

\section{Experimental Results}
\label{sec:exp-results}

\subsection{End-to-End Task Execution}
\label{sec:res-e2e}
In end-to-end execution, all baseline CUAs use a fixed 1\,s wait after each action, since Table~\ref{tab:wait} demonstrates that, among fixed waits of 1, 2, and 3\,s, the 1\,s wait yields the lowest per-step latency. Moreover, for desktop agents, \EchoWait\ itself waits at least 1\,s per step, because its visual stabilization compares at least two screenshots; the baselines thus never wait longer than \Echo. Table~\ref{tab:e2e} summarizes the results.

\begin{table}[t]
\centering
\footnotesize
\setlength{\tabcolsep}{2.5pt}
\resizebox{\columnwidth}{!}{%
\begin{tabular}{@{}cccccc@{}}
\toprule
\multirow{3}{*}{\begin{tabular}{@{}c@{}}Model\\(GPU)\end{tabular}} & \multirow{3}{*}{System} & Average & Per-step & Steps & Success \\
 & & task & latency & per & rate \\
 & & time (s) & (s) & task & (\%) \\
\midrule
\multirow{5}{*}{\begin{tabular}{@{}c@{}}OpenCUA-7B\\(L40S)\end{tabular}}
  & \AR     & $247$         & $11.0$        & $22.5$ & $34.1$ \\
  & \SD     & $149$         & $6.71$        & $22.1$ & $32.1$ \\
  & \SSSD   & $141$         & $6.34$        & $22.3$ & $28.1$ \\
  & \PF     & $140$         & $7.03$        & $19.9$ & $32.0$ \\
  & \Echo   & $\bm{114}$    & $\bm{5.09}$   & $22.5$ & $31.0$ \\
\midrule
\multirow{5}{*}{\begin{tabular}{@{}c@{}}OpenCUA-72B\\(A100)\end{tabular}}
  & \AR     & $627$         & $27.8$        & $22.6$ & $43.0$ \\
  & \SD     & $469$         & $19.1$        & $24.5$ & $43.0$ \\
  & \SSSD   & $464$         & $18.4$        & $25.2$ & $46.0$ \\
  & \PF     & $612$         & $24.7$        & $24.8$ & $42.0$ \\
  & \Echo   & $\bm{335}$    & $\bm{15.0}$   & $22.3$ & $44.0$ \\
\midrule
\multirow{5}{*}{\begin{tabular}{@{}c@{}}OpenCUA-7B\\(RTX 3090)\end{tabular}}
  & \AR     & $270$         & $11.9$        & $22.6$ & $29.5$ \\
  & \SD     & $152$         & $7.48$        & $20.3$ & $29.3$ \\
  & \SSSD   & $164$         & $7.50$        & $21.9$ & $30.6$ \\
  & \PF     & $184$         & $9.31$        & $19.7$ & $30.5$ \\
  & \Echo  & $\bm{129}$     & $\bm{6.03}$   & $21.4$ & $28.5$ \\
\midrule
\multirow{5}{*}{\begin{tabular}{@{}c@{}}GUI-Owl-7B\\(L40S)\end{tabular}}
  & \AR     & $60.1$ & $5.06$ & $11.9$ & $26.0$ \\
  & \SD     & $38.8$ & $3.33$ & $11.7$ & $26.0$ \\
  & \SSSD   & $41.2$ & $3.52$ & $11.7$ & $26.0$ \\
  & \PF     & $41.1$ & $3.37$ & $12.2$ & $26.0$ \\
  & \Echo   & $\bm{34.1}$ & $\bm{2.88}$ & $11.9$ & $29.0$ \\
\bottomrule
\end{tabular}%
}
\caption{End-to-end execution on OSWorld-100.}
\label{tab:e2e}
\end{table}

\noindent{\bf Comparison with \AR.}
\Echo\ substantially reduces average task time while preserving success rates. For OpenCUA-7B on both L40S and RTX 3090, \Echo\ reduces average task time by more than 50\%. For OpenCUA-72B on A100, \Echo\ reduces average task time by roughly 47\%. \Echo\ has nearly the same steps per task as \AR, which reflects that the efficiency gain comes mainly from faster steps. \EchoWait\ thus cuts per-step latency without lengthening trajectories.

\noindent{\bf Comparison with the Other Baselines.}
\Echo\ consistently outperforms all speculative decoding baselines in average task time. For OpenCUA-7B hosted on RTX 3090, \Echo\ achieves an average task time of 129\,s, outperforming \SD\ by 15.1\%, \SSSD\ by 21.3\%, and \PF\ by 29.9\%. Although \Echo\ takes slightly more steps per task than \SD\ (21.4 vs.\ 20.3), its 19.4\% lower per-step latency translates into a 15.1\% reduction in average task time. Similarly, for OpenCUA-7B hosted on L40S and OpenCUA-72B hosted on A100, \Echo\ outperforms these baselines by 18.6--45.3\% in average task time, which is driven by an 18.5--39.3\% reduction in per-step latency.
On GUI-Owl-7B, \Echo\ reduces average task time by 43.3\% over \AR\ and by 12.1--17.2\% over the other baselines.
Section~\ref{sec:res-speed} isolates the decoding speedup via trajectory replay.

\subsection{Decoding Throughput}
\label{sec:res-speed}
Table~\ref{tab:throughput} compares the decoding throughput of \EchoTree\ with \AR\ and the speculative decoding baselines in trajectory replay on OSWorld-100.

\begin{table}[t]
\centering
\footnotesize
\setlength{\tabcolsep}{4pt}
\begin{tabular}{@{}cccc@{}}
\toprule
\multirow{2}{*}{Setting} & \multicolumn{3}{c}{Throughput of \EchoTree\ over (\%)} \\
\cmidrule(l){2-4}
 & \makebox[4.5em][c]{\AR} & \makebox[4.5em][c]{\SSSD} & \makebox[4.5em][c]{\SD} \\
\midrule
\multicolumn{4}{@{}l@{}}{\emph{Different models with greedy decoding and batch size $1$}} \\
OpenCUA-7B          & $+133$  & $+20.7$ & $+25.5$ \\
OpenCUA-32B         & $+133$  & $+21.6$ & $+24.8$ \\
GUI-Owl-7B          & $+144$  & $+13.9$ & $+11.2$ \\
EvoCUA-8B           & $+106$  & $+14.8$ & $+9.05$ \\
UI-TARS-1.5-7B      & $+55.2$ & $-0.9$  & $+5.1$  \\
\midrule
\multicolumn{4}{@{}l@{}}{\emph{OpenCUA-7B with stochastic decoding and batch size $1$}} \\
Temperature = $0.7$ & $+112$  & $+14.8$ & $+27.3$ \\
\midrule
\multicolumn{4}{@{}l@{}}{\emph{OpenCUA-7B with greedy decoding and varying batch sizes}} \\
Batch size $2$        & $+96.0$ & $+17.1$ & $+20.4$ \\
Batch size $4$        & $+62.1$ & $+15.5$ & $+14.0$ \\
Batch size $8$        & $+38.3$ & $+9.05$ & $+9.25$ \\
\bottomrule
\end{tabular}
\caption{Trajectory replay on OSWorld-100 across desktop models, decoding strategies, and batch sizes.}
\label{tab:throughput}
\end{table}

\noindent{\bf Comparison with Baselines.}
\EchoTree\ substantially outperforms \AR, improving decoding throughput by more than 50\% on every desktop CUA. \EchoTree's gains over \SSSD\ and \SD\ reach 21.6\% and 25.5\%. UI-TARS-1.5-7B is the exception: it keeps every earlier response in its prompt so that \SSSD\ and \SD\ can already retrieve them. Appendix~\ref{sec:app-history} further investigates how different designs of CUAs affect the outperformance of \EchoTree. We also compare against EAGLE-3~\citep{li2025eagle3} on GUI-Owl-7B in Appendix~\ref{sec:app-eagle3}, where \EchoTree\ improves throughput by 23.2\%.

\noindent{\bf Stochastic Decoding.}
\EchoTree\ remains faster than all baselines under stochastic sampling. On OpenCUA-7B at temperature 0.7, it improves throughput by 112\% over \AR, 14.8\% over \SSSD, and 27.3\% over \SD. Unlike under greedy decoding, its gains over \SSSD\ and \SD\ now differ noticeably.

\noindent{\bf Varying Batch Sizes.}
When multiple tasks share a GPU, \EchoTree\ remains faster than \AR, \SSSD, and \SD\ on OpenCUA-7B, but its gains over all three decrease as the batch size grows: from batch size 1 to 8, its gain over \AR\ shrinks to less than a third, whereas its gains over \SSSD\ and \SD\ shrink to 44\% and 36\%. Appendix~\ref{sec:app-batch} analyzes this trend.

\subsection{Lossless Speedup}
\label{sec:res-lossless}

We compare \EchoTree\ with \AR\ against a baseline of two independent \AR\ runs (\AR/\AR) in Table~\ref{tab:fidelity}, measuring the divergence rate and the same-action rate in trajectory replay. On every CUA, \EchoTree's divergence rate and same-action rate differ only slightly from those of \AR/\AR, confirming that \EchoTree\ is lossless in practice. Appendix~\ref{sec:app-fidelity} shows that \SSSD\ and \SD\ exhibit the same small gap.

\begin{table}[t]
\centering
\footnotesize
\setlength{\tabcolsep}{3pt}
\begin{tabular}{@{}ccccc@{}}
\toprule
\multirow{2}{*}{Model} & \multicolumn{2}{c}{Divergence rate} & \multicolumn{2}{c}{Same-action rate (\%)} \\
\cmidrule(lr){2-3}\cmidrule(l){4-5}
 & \EchoTree & \AR/\AR & \EchoTree & \AR/\AR \\
\midrule
OpenCUA-7B     & $7.25$ & $7.02$ & $76.7$ & $77.2$ \\
OpenCUA-32B    & $4.43$ & $3.89$ & $83.9$ & $86.5$ \\
GUI-Owl-7B     & $2.18$ & $2.01$ & $93.6$ & $94.2$ \\
EvoCUA-8B      & $4.28$ & $4.17$ & $93.6$ & $93.5$ \\
UI-TARS-1.5-7B & $8.09$ & $7.83$ & $89.6$ & $88.4$ \\
\bottomrule
\end{tabular}
\caption{Divergence rate and same-action rate in trajectory replay on OSWorld-100.}
\label{tab:fidelity}
\end{table}

\section{Ablations and Extended Studies}
\label{sec:ablations}

\subsection{Post-Action Wait-Time Optimization}
\label{sec:res-wait}

We design experiments to show how the CUA serving environment affects post-action waiting and to confirm the utility of speculative early inference and draft recycling in \EchoWait. All experiments run OpenCUA-7B with \EchoTree\ (Table~\ref{tab:wait}).

\begin{table*}[t]
\centering
\footnotesize
\setlength{\tabcolsep}{2.5pt}
\resizebox{\textwidth}{!}{%
\begin{tabular}{@{}cccccccccccc@{}}
\toprule
\multirow{3}{*}{Env.} & \multirow{3}{*}{Policy}
  & \multicolumn{5}{c}{OSWorld-SS}
  & \multicolumn{5}{c}{OSWorld-$100$} \\
\cmidrule(lr){3-7}\cmidrule(l){8-12}
 & & Wait per & Stale & Idle & Per-step & Average task
   & Wait per & Stale & Idle & Per-step & Average task \\
 & & step (s) & rate (\%) & rate (\%) & latency (s) & time (s)
   & step (s) & rate (\%) & rate (\%) & latency (s) & time (s) \\
\midrule
\multirow{5}{*}{Crowded}
  & \Wait{1}     & $1.58$ & $36.2$ & $32.4$ & $6.30$ & $184$ & $1.64$ & $16.9$ & $31.9$ & $6.23$ & $138$ \\
  & \Wait{2}     & $2.54$ & $27.9$ & $39.3$ & $7.50$ & $180$ & $2.58$ & $12.2$ & $41.5$ & $7.19$ & $149$ \\
  & \Wait{3}     & $3.52$ & $19.4$ & $47.9$ & $8.19$ & $224$ & $3.60$ & $9.4$  & $48.7$ & $7.99$ & $182$ \\
  & \Stabilizer  & $2.91$ & $23.8$ & $43.2$ & $7.53$ & $208$ & $2.75$ & $11.0$ & $41.2$ & $7.27$ & $149$ \\
  & \Echo        & $2.95$ & $20.8$ & $17.8$ & $6.05$ & $174$ & $2.80$ & $9.6$  & $18.8$ & $5.86$ & $129$ \\
\midrule
\multirow{5}{*}{Clean}
  & \Wait{1}     & $1.14$ & $18.5$ & $24.6$ & $5.41$ & $148$ & $1.19$ & $9.6$ & $25.4$ & $5.46$ & $123$ \\
  & \Wait{2}     & $2.15$ & $15.0$ & $35.3$ & $6.55$ & $155$ & $2.19$ & $7.8$ & $35.7$ & $6.48$ & $123$ \\
  & \Wait{3}     & $3.14$ & $10.5$ & $44.5$ & $7.39$ & $206$ & $3.19$ & $4.4$ & $43.9$ & $7.44$ & $154$ \\
  & \Stabilizer  & $1.86$ & $13.4$ & $31.5$ & $5.92$ & $193$ & $1.70$ & $7.3$ & $31.3$ & $5.84$ & $139$ \\
  & \Echo        & $1.81$ & $11.8$ & $8.3$  & $4.95$ & $126$ & $1.68$ & $4.9$ & $9.2$  & $4.86$ & $104$ \\
\bottomrule
\end{tabular}%
}%
\caption{End-to-end execution across different environments and wait policies on OSWorld-SS and OSWorld-100. }
\label{tab:wait}
\end{table*}

\noindent{\bf Effect of Crowded Environments.}
Besides the \emph{clean} environment used in all other experiments, we evaluate a \emph{crowded} environment that throttles internet bandwidth and restricts VM CPU and memory (Appendix~\ref{sec:app-env-config}). Since throttling mainly affects online tasks, we also evaluate OSWorld-SS, a 50-task subset of OSWorld requiring internet access; together, OSWorld-SS and the crowded environment more closely reflect an everyday user environment. Although OSWorld-SS overlaps with the training tasks of the GRU drafter, this overlap affects all runs in Table~\ref{tab:wait} equally.
Crowding raises per-step latency by 14--16\% for a 1\,s wait (\Wait{1}) and by 21--22\% for \Echo, which adapts to slower GUI updates by waiting 63--67\% longer per step. Stale screenshots become more common, most of all on OSWorld-SS, where page loads take longer: the stale rate rises from 18.5\% to 36.2\% under \Wait{1}, but only from 11.8\% to 20.8\% under \Echo. There, \Echo\ still cuts per-step latency by 4.0\% and average task time by 5.4\% over \Wait{1}.

\noindent{\bf Effect of \EchoWait.}
We ablate \EchoWait\ on OSWorld-100 against fixed waits of 1, 2, and 3\,s, denoted \Wait{1}, \Wait{2}, and \Wait{3}. Among fixed waits, extending the delay beyond 1\,s lowers the stale rate but increases per-step latency by 15--28\% and average task time by 8--32\% in the crowded environment; thus, across clean and crowded environments, waiting 1\,s (\Wait{1}) is the most suitable choice when adaptive waiting is not used. Comparing \Echo\ against \Wait{1} on OSWorld-100 shows that \EchoWait\ improves both screenshot freshness and speed despite waiting longer per step. In the clean environment, \Echo\ lowers the stale rate by 49.0\%, per-step latency by 11.0\%, and average task time by 15.4\%.
In the crowded environment, \Echo\ cuts the stale rate by 43.2\% while still reducing per-step latency by 5.9\% and average task time by 6.5\%.

\noindent{\bf Effect of Early Inference and Draft Recycling.}
To isolate early inference and draft recycling, we ablate both from \EchoWait\ and keep only adaptive visual stabilization, denoted \Stabilizer. In the crowded environment, \Stabilizer\ and \Echo\ wait almost equally long per step, yet \Echo\ reduces per-step latency by about 20\% on both test sets, which reflects that early inference and draft recycling improve GPU utilization. \Echo\ thus achieves even lower per-step latency than \Wait{1}, although it waits more than 1\,s longer per step.

\subsection{\EchoTree\ Design}
\label{sec:res-ablation}

\begin{table}[t]
\centering
\footnotesize
\setlength{\tabcolsep}{4pt}
\begin{tabular}{@{}ccc@{}}
\toprule
\multirow{3}{*}{Variant} & \multicolumn{2}{c}{Change over \EchoTree\ (\%)} \\
\cmidrule(l){2-3}
 & \multirow{2}{*}{Throughput} & Average \\
 & & accepted tokens \\
\midrule
\multicolumn{3}{@{}l}{\emph{Drafting sources}} \\
Intra-task drafting only    & $-15.8$ & $-22.0$ \\
Cross-task drafting only    & $-24.0$ & $-29.5$ \\
\midrule
\multicolumn{3}{@{}l}{\emph{Tree size}} \\
31 nodes            & $-3.43$ & $+8.7$  \\
63 nodes            & $-5.26$ & $+14.3$ \\
\midrule
\multicolumn{3}{@{}l}{\emph{GRU hidden size}} \\
$d = 128$ (19.8M params) & $-2.40$ & $-3.95$ \\
$d = 256$ (39.9M params) & $+0.07$ & $-1.3$  \\
\bottomrule
\end{tabular}
\caption{Ablations of \EchoTree\ (trajectory replay).}
\label{tab:ablation}
\end{table}

We ablate the drafting sources, tree size, and GRU drafter width of \EchoTree\ on OpenCUA-7B using trajectory replay. The results are in Table~\ref{tab:ablation}. Removing either drafting source lowers both throughput and average accepted tokens, and removing intra-task drafting hurts more than removing the GRU drafter, so the two sources are complementary and the current trajectory contributes more. Enlarging the tree beyond 15 nodes accepts more tokens but lowers throughput, as the extra verification cost outweighs the gain. Narrowing the GRU from 512 (used by \EchoTree) to 128 lowers both metrics, whereas 256 matches 512 in throughput.

\subsection{Adaptation to MobileWorld}
\label{sec:res-mobile}

To verify that our OSWorld findings transfer to mobile CUAs, we evaluate MemGUI-8B-SFT and Qwen3-VL-8B on MobileWorld with two-fold cross-validation (Section~\ref{sec:setup}).

\begin{table}[t]
\centering
\footnotesize
\setlength{\tabcolsep}{2.5pt}
\resizebox{\columnwidth}{!}{%
\begin{tabular}{@{}cccccc@{}}
\toprule
\multirow{3}{*}{\begin{tabular}{@{}c@{}}Model\\(GPU)\end{tabular}} & \multirow{3}{*}{System} & Average & Per-step & Steps & Success \\
 & & task & latency & per & rate \\
 & & time (s) & (s) & task & (\%) \\
\midrule
\multirow{5}{*}{\begin{tabular}{@{}c@{}}MemGUI-8B-SFT\\(L40S)\end{tabular}}
  & \AR    & $313$      & $13.35$       & $23.4$ & $17.1$ \\
  & \SD    & $153$      & $6.25$        & $24.5$ & $19.7$ \\
  & \SSSD  & $161$      & $6.86$        & $23.5$ & $19.7$ \\
  & \PF    & $162$      & $6.44$        & $25.1$ & $16.2$ \\
  & \Echo  & $\bm{146}$ & $\bm{5.61}$   & $26.0$ & $16.2$ \\
\midrule
\multirow{5}{*}{\begin{tabular}{@{}c@{}}Qwen3-VL-8B\\(L40S)\end{tabular}}
  & \AR    & $126$ & $5.15$  & $24.4$ & $8.5$  \\
  & \SD    & $81$  & $3.37$  & $24.0$ & $6.8$  \\
  & \SSSD  & $98$  & $3.66$  & $26.9$ & $9.4$  \\
  & \PF    & $91$  & $3.27$  & $27.9$ & $11.1$ \\
  & \Echo  & $\bm{76}$  & $\bm{3.15}$  & $24.1$ & $8.5$  \\
\bottomrule
\end{tabular}%
}
\caption{End-to-end execution on MobileWorld.}
\label{tab:e2e-mobile}
\end{table}

\begin{table}[t]
\centering
\footnotesize
\setlength{\tabcolsep}{4pt}
\begin{tabular}{@{}lcc@{}}
\toprule
 & MemGUI-8B-SFT & Qwen3-VL-8B \\
\midrule
\multicolumn{3}{@{}l}{\emph{Throughput of \EchoTree\ over (\%)}} \\
\AR        & $+209$  & $+185$  \\
\SSSD      & $+24.4$ & $+48.9$ \\
\SD        & $+4.5$  & $+8.7$  \\
\midrule
\multicolumn{3}{@{}l}{\emph{Divergence rate}} \\
\EchoTree  & $4.68$  & $3.30$ \\
\AR/\AR    & $4.69$  & $3.37$ \\
\midrule
\multicolumn{3}{@{}l}{\emph{Same-action rate (\%)}} \\
\EchoTree  & $85.3$ & $93.5$ \\
\AR/\AR    & $86.0$ & $93.8$ \\
\bottomrule
\end{tabular}
\caption{Trajectory replay on MobileWorld.}
\label{tab:replay-mobile}
\end{table}

\noindent{\bf End-to-End Task Execution.}
As on OSWorld, \Echo\ achieves the lowest average task time and per-step latency on both mobile CUAs while keeping steps per task and success rates comparable to \AR\ (Table~\ref{tab:e2e-mobile}). On MemGUI-8B-SFT, \Echo\ cuts average task time by 53.4\% over \AR\ and by 4.6--9.9\% over \SD, \SSSD, and \PF, driven by a 10.2--18.2\% reduction in per-step latency relative to the speculative decoding baselines. On Qwen3-VL-8B, \Echo\ reduces average task time by 39.7\% over \AR\ and by 6.2--22.4\% over \SD, \SSSD, and \PF.

\noindent{\bf Decoding Throughput.}
With the GRU drafter fine-tuned on MobileWorld trajectories, \EchoTree\ improves decoding throughput over \AR\ by 209\% on MemGUI-8B-SFT and 185\% on Qwen3-VL-8B (Table~\ref{tab:replay-mobile}). It also consistently outperforms \SSSD\ and \SD.

\noindent{\bf Lossless Speedup.}
\EchoTree's divergence and same-action rates are comparable to those of \AR/\AR\ on both mobile CUAs (Table~\ref{tab:replay-mobile}), confirming that \EchoTree\ remains lossless in practice.

\section{Conclusion}
\label{sec:conclusion}

\Echo\ shortens the MLLM calls and leverages the post-action waits of a CUA.
\EchoTree\ verifies drafts from earlier responses and from a small GRU in one speculation tree.
\EchoWait\ releases settled screenshots, uses the wait for prefill and early inference, and passes the tokens of canceled trials to \EchoTree\ as drafts.
On OSWorld and MobileWorld, \Echo\ decodes 1.55--3.09$\times$ as fast as autoregressive decoding and cuts average task time by 39.7--53.8\% with comparable task success.

\section*{Limitations}

\Echo\ works inside the serving stack: \EchoTree\ changes how the engine decodes, and \EchoWait\ starts and cancels requests on it.
It therefore targets self-hosted open-weight CUAs, the setting of all our experiments.

The GRU drafter and the acceptance rates are built offline from each model's own trajectories from other tasks.
Building them takes under an hour for the 7B--8B models (Appendix~\ref{sec:app-models}), and the ones built for OpenCUA-32B serve OpenCUA-72B unchanged, but a CUA with a different tokenizer needs its own.

We target deployments in which one model server handles one or a few agents.
When more requests share the server, each decoding pass has less spare compute~\citep{wang-etal-2026-agentspec}, and the early trials of \EchoWait\ compete with other requests instead of filling idle time.
At batch size 8, \EchoTree\ is still 38\% faster than \AR\ (Table~\ref{tab:throughput}).

Our experiments cover desktop tasks from OSWorld and Android tasks from MobileWorld; we have not evaluated other operating systems or browser-only agents.

\bibliography{refs}

\clearpage
\appendix
\addtocontents{toc}{\protect\setcounter{tocdepth}{2}}%
\renewcommand{\contentsname}{Appendix Contents}
\tableofcontents
\section{Response Repetition Analysis}
\label{sec:app-repetition}

This section provides the empirical analysis behind Section~\ref{sec:intro}, examining intra-task and cross-task token repetition on OpenCUA-7B and comparing \SSSD\ against \SD\ across steps on OSWorld-100.

\subsection{Token Repetition}
\label{sec:app-rep-tokens}

\noindent{\bf Setup and Definitions.}
We analyze OpenCUA-7B's recorded \AR\ trajectories on OSWorld-100 (Appendix~\ref{sec:app-replay}), using its offline trajectories from the disjoint 261 OSWorld tasks as the cross-task reference (the same trajectories used to build the \SSSD\ datastore, Appendix~\ref{sec:app-models}).
For a given minimum segment length $n$, a generated response token counts as repeated from a text source if it belongs to at least one contiguous $n$-token segment that appears verbatim in that source.
All numbers reported in Section~\ref{sec:intro} use $n = 8$.

Table~\ref{tab:rep-tokens} reports token repetition rates across steps on OSWorld-100, where every entry gives the percentage of all generated response tokens in the corresponding column.
In the \emph{Matched source} column, \emph{Same task} covers tokens appearing in an $n$-token segment from earlier responses in the same task, and \emph{Same task, not in prompt} covers the subset of those tokens that do not appear in any $n$-token segment of the current call's prompt.
\emph{Other tasks} covers tokens appearing in an $n$-token segment from the offline trajectories of the 261 other tasks, and \emph{Same or other tasks} covers tokens appearing in an $n$-token segment from either earlier responses in the same task or the offline trajectories of other tasks.

\begin{table}[t]
\centering
\footnotesize
\setlength{\tabcolsep}{3pt}
\begin{tabular}{@{}lcccc@{}}
\toprule
\multirow{2}{*}{Matched source} & \multirow{2}{*}{All} & Steps & Steps & Step \\
 & & 1--2 & 3--8 & 9+ \\
\midrule
Same task                 & $41.2$ & $6.1$  & $22.8$ & $50.7$ \\
Same task, not in prompt  & $33.9$ & $4.8$  & $18.6$ & $41.9$ \\
Other tasks               & $48.9$ & $54.9$ & $51.1$ & $47.6$ \\
Same or other tasks       & $66.5$ & $57.1$ & $59.5$ & $69.8$ \\
\bottomrule
\end{tabular}
\caption{Token repetition rates (\%) for OpenCUA-7B on OSWorld-100 ($n = 8$).}
\label{tab:rep-tokens}
\end{table}

\noindent{\bf Findings.}
Overall, 41.2\% of generated tokens repeat earlier responses in the same task and 48.9\% repeat responses from other tasks, jointly covering 66.5\% of all tokens.
Across a trajectory, the two sources complement each other.
Intra-task repetition rises from 6.1\% in steps 1--2 to 50.7\% from step 9 onward, whereas cross-task repetition is already 54.9\% in steps 1--2 and remains 47.6\% from step 9 onward.
For a text coding agent, AgentSpec~\citep{wang-etal-2026-agentspec} finds that repetition across user queries is rare; in contrast, nearly half of OpenCUA-7B's tokens repeat responses from other tasks, so \EchoTree\ also drafts from cross-task history.
Because OpenCUA-7B keeps only earlier actions in its prompt and drops prior reasoning (Table~\ref{tab:models}), 33.9\% of all generated tokens repeat earlier same-task responses without appearing in the current prompt.
The prompt thus retains only 17.5\% of intra-task repetition at $n = 8$.

\begin{table}[t]
\centering
\footnotesize
\setlength{\tabcolsep}{6pt}
\begin{tabular}{@{}ccc@{}}
\toprule
Segment length $n$ & Same task (\%) & Other tasks (\%) \\
\midrule
$4$  & $64.9$ & $82.5$ \\
$8$  & $41.2$ & $48.9$ \\
$12$ & $28.8$ & $26.5$ \\
$16$ & $21.5$ & $14.0$ \\
\bottomrule
\end{tabular}
\caption{Token repetition rates for OpenCUA-7B on OSWorld-100 across segment lengths $n$.}
\label{tab:rep-n}
\end{table}

\noindent{\bf Sensitivity to Segment Length.}
Table~\ref{tab:rep-n} shows how repetition varies with minimum segment length $n$.
Shorter segments capture common phrasing and formatting (64.9\% same-task and 82.5\% cross-task at $n = 4$), whereas longer segments capture longer repeated passages, which occur more often within the same task (21.5\% same-task vs.\ 14.0\% cross-task at $n = 16$).
OpenCUA-7B's prompt retention of intra-task repetition similarly declines with segment length, from 28.0\% at $n = 4$ to 17.5\% at $n = 8$ and 12.8\% at $n = 16$.

\subsection{Comparison Between \SSSD\ and \SD}
\label{sec:app-sssd-sd}

Table~\ref{tab:repetition} compares \SSSD\ against the tree variant of \SD\ across steps on OSWorld-100 trajectory replay (L40S, greedy decoding, batch size~1, Appendix~\ref{sec:app-replay}), reporting \SSSD's percentage throughput gain over \SD\ within each step range.

\begin{table}[t]
\centering
\footnotesize
\setlength{\tabcolsep}{3.5pt}
\begin{tabular}{@{}lcccc@{}}
\toprule
\multirow{2}{*}{Model} & \multirow{2}{*}{All} & Steps & Steps & Step \\
 & & 1--2 & 3--8 & 9+ \\
\midrule
OpenCUA-7B  & $+4.0$ & $+25.3$ & $+15.4$ & $-1.6$  \\
OpenCUA-32B & $+2.7$ & $+28.3$ & $+17.2$ & $-4.2$  \\
GUI-Owl-7B  & $-2.4$ & $+13.6$ & $+1.8$  & $-14.5$ \\
EvoCUA-8B   & $-5.0$ & $+10.5$ & $+5.9$  & $-8.3$  \\
\bottomrule
\end{tabular}
\caption{Throughput gain (\%) of \SSSD\ over \SD\ across steps on OSWorld-100.}
\label{tab:repetition}
\end{table}

Across all four desktop CUAs with condensed prompts, neither drafter dominates throughout a task.
In the first two steps, before task history accumulates, \SSSD\ outperforms \SD\ by 10.5--28.3\%.
From the ninth step onward, as intra-task repetition grows beyond what the condensed prompt retains, \SSSD\ trails \SD\ by 1.6--14.5\%.
By contrast, UI-TARS-1.5-7B keeps every earlier response in full in its prompt (Table~\ref{tab:models}), so \SSSD\ remains faster than \SD\ throughout the task (about +18\% in steps 1--2 and +2\% from step 9 onward).

\section{Implementation Details of \EchoWait}
\label{sec:app-echowait}

This section describes the adaptive visual stabilization, speculative early inference, and draft recycling mechanisms of \EchoWait\ introduced in Section~\ref{sec:early-start}.

\subsection{Adaptive Visual Stabilization}
\label{sec:app-stabilizer}

\noindent{\bf Pixel Comparison.}
After an action executes, \EchoWait\ polls the screen periodically to detect when the GUI has settled.
For desktop agents, it captures the first screenshot 0.5\,s after the action completes and takes each subsequent screenshot 0.5\,s after the previous capture finishes.
For mobile agents, these intervals are 0.25\,s and 0.3\,s, respectively.
Between consecutive screenshots, a pixel counts as changed whenever any RGB channel differs by more than 16, ignoring changes in the status bar and notification banner regions.
If at most 2,000 pixels change, \EchoWait\ releases the newer screenshot.
Otherwise, the newer screenshot becomes the reference and polling continues.

\noindent{\bf Timeout Rules.}
If the screen has not settled within 9\,s after the action completes, \EchoWait\ times out and releases the latest screenshot.
When the CUA outputs a WAIT action (an action that performs no GUI interaction and only pauses), every wait policy sleeps for 2\,s and then captures a single screenshot.

\subsection{Speculative Early Inference and Draft Recycling}
\label{sec:app-early-inf}

\noindent{\bf Context Prefill, Speculative Trials, and Draft Recycling.}
While an action executes, \EchoWait\ sends the next prompt without its final user message (which carries the new screenshot) to the MLLM so that the serving engine caches this shared prefix as the GUI updates.
Each captured screenshot triggers a speculative inference trial on the prompt it produces, with at most one active trial per task.
If a newer screenshot is identical to that of the running trial and thus produces the same prompt, polling stops and the running trial continues uninterrupted.
If more than 2,000 pixels change in the newer screenshot, \EchoWait\ cancels the running trial and starts a new one on that screenshot while continuing to poll the screen.
If the newer screenshot passes the 2,000-pixel check but is not identical to the running trial's screenshot, \EchoWait\ cancels the running trial, stops polling, and starts a new inference call on the newer screenshot.
For draft recycling, the serving engine retains the tokens generated by the most recently canceled trial and passes them to \EchoTree\ as candidate drafts for the restarted call.

\section{Experimental Setup Details}
\label{sec:app-setup}

This section provides full details on the agent configurations, offline data splits, serving hardware, evaluation protocols, and metrics introduced in Section~\ref{sec:setup}.

\subsection{Agent Systems and Serving Configurations}
\label{sec:app-models}

\begin{table}[t]
\centering
\footnotesize
\setlength{\tabcolsep}{3pt}
\newcommand{\cell}[1]{\begin{tabular}[t]{@{}l@{}}#1\end{tabular}}
\begin{tabular}{@{}lccl@{}}
\toprule
\multirow{2}{*}{Model} & Step & Screen- & Earlier steps \\
 & limit & shots & in the prompt \\
\midrule
\multicolumn{4}{@{}l}{\emph{OSWorld}} \\
OpenCUA     & $100$ & $3$ & \cell{Each step's action,\\reasoning dropped} \\
GUI-Owl     & $15$  & $2$ & \cell{One-line conclusion\\per step} \\
EvoCUA      & $50$  & $5$ & \cell{Last 4 responses without\\reasoning; actions of\\older steps} \\
UI-TARS-1.5 & $15$  & $5$ & \cell{Every response in full,\\reasoning included} \\
\midrule
\multicolumn{4}{@{}l}{\emph{MobileWorld}} \\
MemGUI      & $50$  & $1$ & \cell{Last step in detail; its own\\summaries of older steps;\\UI facts it chose to save} \\
Qwen3-VL    & $50$  & $1$ & \cell{One-line conclusion\\per step} \\
\bottomrule
\end{tabular}
\caption{Configurations of the evaluated desktop and mobile CUAs.}
\label{tab:models}
\end{table}
\noindent{\bf Agent Configurations.}
Table~\ref{tab:models} summarizes the configuration of each desktop and mobile CUA.
All agents use their official OSWorld or MobileWorld runners and prompt templates without prompt modifications, and decode greedily at temperature~0 in the main experiments.
Early steps carry fewer screenshots until reaching each agent's per-call limit.
Most desktop agents use a 2,048-token output limit, whereas UI-TARS-1.5-7B retains its default 1,000-token limit.
On MobileWorld, each step supplies only the current screenshot alongside condensed earlier step history (Table~\ref{tab:models}), with a 2,048-token output limit, a 50-step limit, and a 900\,s per-task time limit.

\noindent{\bf OSWorld Task Split.}
From the 369 OSWorld tasks, we exclude 8 tasks that require Google Drive API credentials and reserve 100 disjoint tasks as OSWorld-100.
For the remaining 261 tasks, we use each CUA's offline trajectories to estimate intra-task acceptance rates, train the cross-task GRU drafter, and build the \SSSD\ datastore.
For GRU training, these 261 tasks are split into 221 training tasks and 40 validation tasks for hyperparameter tuning, with no overlap with OSWorld-100.

\noindent{\bf Intra-Task Acceptance Rates.}
For each response prefix in the offline trajectories, we construct the intra-task candidate speculation tree from earlier responses of the same task and label each node as accepted or rejected against the recorded continuation.
We estimate node acceptance rates by tree depth and match length, refine them with candidate match features, and smooth sparse counts across coarser depth and match-length groups so \EchoTree\ can rank candidate nodes reliably at inference time.
Computing these statistics takes only a few minutes on a CPU.

\noindent{\bf Cross-Task GRU Drafter.}
The cross-task drafter is a two-layer GRU with hidden size 512 that uses the target model's vocabulary and ties its input and output embeddings with an output bias, totaling 81.2M parameters.
We train it for four epochs on 64-token response windows from the 221 training tasks and validate on the 40 validation tasks using AdamW with a peak learning rate of $2\times10^{-3}$, weight decay 0.01, batch size 64, gradient clipping at 1.0, and a 200-step linear warm-up followed by cosine decay.
Training finishes in under an hour on a single GPU or CPU for the 7B--8B models and takes 8 hours on CPU for the 32B model.
The 72B model directly reuses the acceptance rates, GRU drafter, and \SSSD\ datastore from the 32B model.

\noindent{\bf Baseline Decoders.}
\SSSD\ uses its official implementation with a datastore built from each CUA's trajectories on the 261 offline tasks, while \SD\ uses the tree variant in~\citet{DBLP:conf/nips/suffixdecoding}.
Both \SSSD\ and \SD\ draft up to 15 tokens per verification pass to match \EchoTree, whereas \PF\ drafts up to 64 tokens.
Neither \SD\ nor \PF\ uses offline trajectories.
Instead, both cache responses generated online during execution.

\noindent{\bf MobileWorld Task Split.}
We evaluate MobileWorld with two-fold cross-validation over its 117 GUI-only tasks.
Each fold is evaluated using acceptance rates, an \SSSD\ datastore, and a GRU drafter built from the agent's own \AR\ trajectories on the complementary fold, with the mobile GRU drafter initialized from the 8B desktop drafter and fine-tuned on those trajectories.

\noindent{\bf Serving Hardware and Engine.}
All MLLM serving engines run vLLM~\citep{kwon2023vllm} in \texttt{bf16} with prefix caching enabled, a 32,768-token context window, greedy decoding, and batch size~1 unless noted otherwise.
\EchoTree\ verifies its 15 drafted tokens in a single forward pass.
The 32B model runs with two-GPU tensor parallelism across both L40S GPUs over shared memory.
The 72B model runs with two-GPU tensor parallelism on a second server equipped with two 80\,GB PCIe NVIDIA A100 GPUs and a 5\,GiB KV cache per GPU, also paired with a separate VM host.
The RTX~3090 experiments run on a single 24\,GB GPU on a machine that also hosts the VM, reserving a 4\,GiB KV cache alongside the 15.5\,GiB \texttt{bf16} model weights.

\noindent{\bf Artifacts and Licenses.}
OpenCUA and GUI-Owl-7B are released under the MIT license.
EvoCUA-8B, UI-TARS-1.5-7B, MemGUI-8B-SFT, Qwen3-VL-8B-Instruct, OSWorld, MobileWorld, vLLM, the \SD\ implementation, and the EAGLE-3 checkpoint\footnote{\url{https://huggingface.co/Rayzl/qwen2.5-vl-7b-eagle3-sgl}} use Apache 2.0, and \SSSD\ uses the BSD 3-Clause Clear license.

\subsection{End-to-End Execution Protocol}
\label{sec:app-e2e}

\noindent{\bf Task Execution.}
Each task runs once per compared system starting from a fresh environment (a VM on OSWorld or an emulator on MobileWorld).
Execution ends when the CUA outputs DONE or FAIL, reaches its step limit in Table~\ref{tab:models}, or hits a per-task time limit (2,700\,s by default on OSWorld, extended to 4,500\,s for the 72B model, and 900\,s on MobileWorld).
We run the compared systems in an alternating order across tasks so that gradual shifts in host load or network conditions affect them evenly.

\noindent{\bf Baselines.}
All baselines use a fixed 1\,s post-action wait after each action.
To reflect a persistent serving deployment, \SD\ and \PF\ retain their cached responses across tasks throughout a session, including across engine restarts.
For \PF~\citep{pastforward}, we reproduce its speculative decoder, which retrieves up to 64 draft tokens per pass from earlier responses.
We omit \PF's early inference via next-screen prediction and cross-step KV-cache reuse, since both can alter model outputs and cause trajectories to diverge from the original CUA.

\subsection{Trajectory Replay Protocol}
\label{sec:app-replay}

\noindent{\bf Replay Procedure.}
For each CUA, we record one \AR\ trajectory per test task and replay the exact multimodal prompt of every recorded MLLM call to each decoder.
At each step, every decoder receives the exact recorded multimodal prompt regardless of its earlier outputs and predicted actions.
\EchoTree\ indexes the responses it generates within a task and clears this index between tasks. \SD\ and \PF\ keep their caches across tasks, as in end-to-end execution, and \SSSD\ uses its fixed datastore.

\noindent{\bf Varying Batch Sizes.}
At batch size~$B$, $B$ concurrent task streams share one serving engine.
Each stream replays a task's calls sequentially and pulls the next task from the OSWorld-100 pool as soon as the current task finishes, keeping $B$ tasks active until the pool drains.

\noindent{\bf Ablation Variants.}
In Table~\ref{tab:ablation}, the 31-node and 63-node hybrid speculation trees reserve up to 17 and 34 nodes for intra-task candidates, respectively, scaling the 8-of-15 intra-task budget from Section~\ref{sec:echo}.
The smaller GRU drafters with hidden sizes $d = 128$ and $d = 256$ follow the same training recipe as the default 512-unit drafter in Appendix~\ref{sec:app-models}.

\subsection{Metric Definitions}
\label{sec:app-metrics}

\noindent{\bf End-to-End Execution (Tables~\ref{tab:e2e}, \ref{tab:wait}, and~\ref{tab:e2e-mobile}).}
\emph{Task time} is the active duration from the start of the first MLLM call to the completion of the last action or MLLM call, and \emph{average task time} is the mean task time across evaluated tasks.
\emph{Per-step latency} is the total task time divided by the total number of steps across the test tasks.

\noindent{\bf Trajectory Replay (Tables~\ref{tab:throughput}, \ref{tab:fidelity}, \ref{tab:ablation}, and~\ref{tab:replay-mobile}).}
\emph{Throughput} is the total number of generated output tokens divided by the total end-to-end latency of all calls, where each call is measured from request submission to the final token and thus includes image encoding and prefill.
\emph{Average accepted tokens} is the total number of committed tokens divided by the total number of decoding passes, where each pass commits its accepted draft tokens plus one token generated by the target model.
Passes without a draft are included in this average, whereas each call's first token produced by prefill is excluded.
\emph{Divergence rate} measures how often a decoder's output token sequence first departs from \AR\ on identical prompts.
Each diverging call counts as one divergence and contributes tokens up to and including its first mismatch, whereas each identical call contributes all of its output tokens, with the rate reported as divergences per 1,000 counted tokens.
\emph{Same-action rate} is the percentage of calls whose action, extracted from the output using the CUA's own action parser, matches that of \AR\ with the same operation, identical non-coordinate arguments, and every coordinate within 20\,px in Euclidean distance.

\noindent{\bf Post-Action Waiting (Table~\ref{tab:wait}).}
\emph{Wait per step} is the time from the completion of a GUI action to the delivery of the next screenshot to the CUA, including screenshot capture and any stability checks, averaged over the GUI actions of each task (excluding WAIT, DONE, and FAIL) and then across tasks.
\emph{Stale rate} is the per-task fraction of stale steps averaged across tasks.
To check whether a delivered screenshot still matches the screen, the runner captures an unobserved \emph{probe} screenshot after each MLLM call returns and before the returned action executes.
A step is marked \emph{stale} if the screenshot received by its MLLM call differs from this probe by more than 2,000 pixels under the comparison rule in Appendix~\ref{sec:app-stabilizer}.
\emph{Idle rate} is the percentage of task time, pooled across tasks, during which the GPU runs no MLLM inference, measured as the time with no MLLM request in flight at the client.

\section{Factors Behind the Gains of \EchoTree}
\label{sec:res-factors}

Section~\ref{sec:res-speed} shows that \EchoTree's throughput gains over \SSSD\ and \SD\ vary across desktop CUAs and narrow at larger batch sizes. Below we examine how these two trends relate to prompt history retention and prefill overhead.

\subsection{Effect of Prompt History}
\label{sec:app-history}

\begin{table*}[t]
\centering
\footnotesize
\setlength{\tabcolsep}{3.2pt}
\begin{tabular}{@{}ccccccc@{}}
\toprule
\multirow{2}{*}{Model} & Earlier responses & Dropped-history & \multicolumn{3}{c}{Throughput of \EchoTree\ over (\%)} & Accepted tokens of \SSSD \\
\cmidrule(lr){4-6}
 & in the prompt & fraction (\%) & \SSSD & \SD & Faster baseline & with intra-task drafting (\%) \\
\midrule
OpenCUA-32B    & Actions only            & $38.5$ & $+21.6$ & $+24.8$ & $+21.6$ & $+21.0$ \\
OpenCUA-7B     & Actions only            & $37.3$ & $+20.7$ & $+25.5$ & $+20.7$ & $+19.2$ \\
GUI-Owl-7B     & One-line conclusions    & $45.0$ & $+13.9$ & $+11.2$ & $+11.2$ & $+26.1$ \\
EvoCUA-8B      & Last four, no reasoning & $24.1$ & $+14.8$ & $+9.05$ & $+9.05$ & $+26.9$ \\
UI-TARS-1.5-7B & All                     & $0.9$  & $-0.9$  & $+5.1$  & $-0.9$  & $+1.1$  \\
\bottomrule
\end{tabular}
\caption{Prompt history retention and \EchoTree\ gains across desktop CUAs on OSWorld-100.}
\label{tab:history}
\end{table*}

\begin{table*}[t]
\centering
\footnotesize
\setlength{\tabcolsep}{3pt}
\begin{tabular}{@{}cccccccc@{}}
\toprule
\multirow{2}{*}{Model} & \multicolumn{7}{c}{Dropped-history fraction of the call} \\
\cmidrule(l){2-8}
 & 0--5\% & 5--15\% & 15--25\% & 25--35\% & 35--45\% & 45--60\% & 60--100\% \\
\midrule
OpenCUA-32B          & $-2.0$ (101)   & $+2.0$ (201) & $+5.8$ (379)  & $+11.4$ (385) & $+19.5$ (380) & $+31.9$ (411)  & $+73.9$ (402) \\
OpenCUA-7B           & $-1.7$ (100)   & $+2.0$ (207) & $+5.9$ (379)  & $+11.1$ (436) & $+17.3$ (393) & $+32.1$ (443)  & $+70.9$ (317) \\
GUI-Owl-7B           & $-1.2$ (100)   & $+0.0$ (1)   & $+2.7$ (67)   & $+6.5$ (192)  & $+12.9$ (220) & $+32.5$ (287)  & $+89.9$ (338) \\
EvoCUA-8B            & $-0.1$ (250)   & $+6.3$ (745) & $+18.2$ (597) & $+38.7$ (485) & $+75.1$ (428) & $+113.8$ (347) & $+137.4$ (18) \\
UI-TARS-1.5-7B       & $+0.8$ (1,250) & $+5.2$ (58)  & $+12.3$ (6)   & $+21.2$ (2)   & $+61.1$ (1)   & --             & --            \\
\bottomrule
\end{tabular}
\caption{Accepted-token gains (\%) of \SSSD\ with intra-task drafting over \SSSD, by dropped-history fraction (call counts in parentheses).}
\label{tab:dose}
\end{table*}

Desktop CUAs retain very different amounts of earlier response text in their prompts (Table~\ref{tab:models}).
OpenCUA keeps only earlier actions, GUI-Owl keeps a one-line conclusion per step, EvoCUA keeps the last four responses without reasoning, and UI-TARS-1.5 keeps every earlier response in full.
Because \EchoTree's intra-task index lives outside the prompt, it can retrieve recurring reasoning and action text that condensed prompts discard.
To quantify this discarded repetition, we define the \emph{dropped-history fraction} of a call as the share of 4-token spans in its response that occur in earlier responses of the same task but not in the call's own prompt.
Table~\ref{tab:history} pools these spans over all calls of each CUA.

\noindent{\bf Gain Over the Faster Baseline.}
\EchoTree\ outperforms the faster of \SSSD\ and \SD\ by 9.05--21.6\% on the four prompt-condensing CUAs, whose dropped-history fractions range from 24.1\% to 45.0\%.
Conversely, because UI-TARS-1.5-7B keeps every earlier response in its prompt (a dropped-history fraction of only 0.9\%), \SSSD\ can already retrieve directly from the full task history, leaving little room for \EchoTree's intra-task index to add coverage ($-$0.9\% vs.\ \SSSD).
Removing earlier reasoning from UI-TARS-1.5-7B's prompts does not by itself open this gap: the model then writes much shorter responses (27.1 vs.\ 80.7 tokens on average), and \EchoTree\ remains on par with \SSSD\ (+0.6\% in throughput).
Among the four prompt-condensing CUAs, the gain does not rise monotonically with the fraction: GUI-Owl-7B has the highest fraction but a smaller gain than both OpenCUA models, so prompt retention alone does not determine the size of the gain.

\noindent{\bf Isolating Intra-Task Drafting.}
To separate the effect of intra-task retrieval from the cross-task GRU drafter, we simulate an \SSSD\ variant on CPU that also retrieves from intra-task history within \SSSD's own 15-token draft budget and without any learned drafter (evaluated on OSWorld-100).
Adding intra-task retrieval increases average accepted tokens over \SSSD\ by 19.2--26.9\% across the four prompt-condensing CUAs, compared with just 1.1\% on UI-TARS-1.5-7B.
Grouping calls by their dropped-history fraction (Table~\ref{tab:dose}) clarifies the mechanism.
When a call contains almost no dropped history (0--5\%), adding intra-task candidates slightly hurts or has negligible effect, likely because it competes for draft budget without adding new coverage; for OpenCUA and GUI-Owl, these are almost exclusively the first calls of each task, which have no earlier responses to retrieve.
As the dropped-history fraction grows, accepted-token gains rise steeply in every CUA, reaching 70.9--137.4\% in the highest group of the four prompt-condensing CUAs; on UI-TARS-1.5-7B, 1,250 of 1,317 calls fall below 5\%, leaving little to gain.
Because this fraction is measured on the generated response itself, it explains where the gain comes from rather than predicting it before generation.

\subsection{Effect of Batch Size}
\label{sec:app-batch}

Table~\ref{tab:batch} explains why \EchoTree's throughput gains narrow at larger batch sizes by linking them to the serving engine's prefill overhead.
Speculative decoding accelerates only decoding passes, whereas serving concurrent tasks increases the fraction of serving-engine time spent on steps that include a prefill for newly arriving requests.
On OpenCUA-7B, this prefill share rises from 9.6\% at batch size~1 to 13.9\% at batch size~2, 29.3\% at batch size~4, and 43.4\% at batch size~8.
As nearly half of engine time shifts to unaccelerated prefill work, the overall speedup of \EchoTree\ over \AR\ compresses accordingly.
Because \SSSD\ and \SD\ share the same 15-token draft budget and hit the same prefill ceiling, \EchoTree's relative advantage over both baselines erodes much more gradually, remaining above +9\% even at batch size~8.
Meanwhile, \EchoTree's divergence rate stays nearly constant across batch sizes (7.25--7.61), confirming that concurrent batching preserves lossless decoding in practice.

\begin{table}[t]
\centering
\footnotesize
\setlength{\tabcolsep}{3pt}
\resizebox{\columnwidth}{!}{%
\begin{tabular}{@{}cccccc@{}}
\toprule
\multirow{2}{*}{Batch size} & Prefill & \multicolumn{3}{c}{Throughput of \EchoTree\ over (\%)} & Divergence \\
\cmidrule(lr){3-5}
 & share (\%) & \makebox[4.4em][c]{\AR} & \makebox[4.4em][c]{\SSSD} & \makebox[4.4em][c]{\SD} & rate \\
\midrule
$1$ & $9.6$  & $+133$  & $+20.7$ & $+25.5$ & $7.25$ \\
$2$ & $13.9$ & $+96.0$ & $+17.1$ & $+20.4$ & $7.41$ \\
$4$ & $29.3$ & $+62.1$ & $+15.5$ & $+14.0$ & $7.36$ \\
$8$ & $43.4$ & $+38.3$ & $+9.05$ & $+9.25$ & $7.61$ \\
\bottomrule
\end{tabular}%
}
\caption{Prefill share, \EchoTree\ throughput gains, and divergence rate across batch sizes on OpenCUA-7B.}

\label{tab:batch}
\end{table}

\section{Comparison with EAGLE-3}
\label{sec:app-eagle3}

We compare \EchoTree\ against a fine-tuned EAGLE-3~\citep{li2025eagle3} draft head on GUI-Owl-7B under the OSWorld-100 trajectory replay protocol (greedy decoding, batch size~1).
Starting from the public EAGLE-3 drafter checkpoint, we replace 642 unused draft-vocabulary slots with missing GUI-Owl-7B structural tokens and fine-tune the draft head for 3 epochs on the 221 OSWorld training tasks.

\begin{table}[t]
\centering
\footnotesize
\setlength{\tabcolsep}{6pt}
\begin{tabular}{@{}lc@{}}
\toprule
Comparison & Throughput gain (\%) \\
\midrule
\EchoTree\ over EAGLE-3 & $+23.2$ \\
EAGLE-3 over \AR        & $+98.7$ \\
EAGLE-3 over \SSSD      & $-7.4$ \\
EAGLE-3 over \SD        & $-10.3$ \\
\bottomrule
\end{tabular}
\caption{Throughput comparison with EAGLE-3 on GUI-Owl-7B (OSWorld-100). Positive values favor the first method.}
\label{tab:eagle3}
\end{table}

As shown in Table~\ref{tab:eagle3}, although the fine-tuned EAGLE-3 head improves throughput over \AR\ by 98.7\%, \EchoTree\ outperforms it by 23.2\%.
Moreover, EAGLE-3 trails \SSSD\ by 7.4\% and \SD\ by 10.3\%.
Combined with the vocabulary adaptation and fine-tuning overhead required to deploy EAGLE-3 in CUA pipelines, these results highlight the advantages of \EchoTree's token-level hybrid drafting in both throughput and practicality.

\section{Lossless Speedup Across CUAs}
\label{sec:app-fidelity}

Table~\ref{tab:fidelity-baselines} extends Table~\ref{tab:fidelity} in Section~\ref{sec:res-lossless} by comparing the output fidelity of \EchoTree\ against \SSSD\ and \SD\ on the same OSWorld-100 trajectory replays.
Across every desktop CUA, all three speculative decoders exhibit a similar small offset from \AR/\AR, confirming that \EchoTree\ introduces no extra output drift beyond existing speculative decoders.

\begin{table*}[t]
\centering
\footnotesize
\setlength{\tabcolsep}{6pt}
\begin{tabular}{@{}ccccccccc@{}}
\toprule
\multirow{2}{*}{Model} & \multicolumn{4}{c}{Divergence rate} & \multicolumn{4}{c}{Same-action rate (\%)} \\
\cmidrule(lr){2-5}\cmidrule(l){6-9}
 & \AR/\AR & \SSSD & \SD & \EchoTree & \AR/\AR & \SSSD & \SD & \EchoTree \\
\midrule
OpenCUA-7B        & $7.02$ & $7.07$ & $7.14$ & $7.25$ & $77.2$ & $76.8$ & $76.3$ & $76.7$ \\
OpenCUA-32B       & $3.89$ & $4.47$ & $4.55$ & $4.43$ & $86.5$ & $83.0$ & $83.8$ & $83.9$ \\
GUI-Owl-7B        & $2.01$ & $2.04$ & $2.13$ & $2.18$ & $94.2$ & $94.0$ & $94.1$ & $93.6$ \\
EvoCUA-8B         & $4.17$ & $4.15$ & $4.06$ & $4.28$ & $93.5$ & $93.5$ & $93.6$ & $93.6$ \\
UI-TARS-1.5-7B    & $7.83$ & $8.13$ & $7.66$ & $8.09$ & $88.4$ & $90.4$ & $89.2$ & $89.6$ \\
\bottomrule
\end{tabular}
\caption{Divergence and same-action rates across speculative decoders on OSWorld-100.}
\label{tab:fidelity-baselines}
\end{table*}

\section{Post-Action Wait-Time Environments}
\label{sec:app-env}

This section describes the clean and crowded VM environments and the OSWorld-SS subset used for the post-action wait-time experiments in Section~\ref{sec:res-wait}.

\subsection{Clean and Crowded Environments}
\label{sec:app-env-config}

\noindent{\bf Clean Environment.}
Each OSWorld VM runs the Ubuntu desktop image under QEMU/KVM inside a Docker container provisioned with 4 virtual CPUs, 4\,GB of memory, a 1920$\times$1080 display, and an unthrottled network connection.

\noindent{\bf Crowded Environment.}
The crowded environment adds network throttling and local resource contention to the same VM.
Inside the container, Linux traffic control via \texttt{tc} and \texttt{netem} shapes external network traffic to the Lighthouse ``slow 4G'' profile (150\,ms round-trip latency, 1.6\,Mbps download bandwidth, and 750\,kbps upload bandwidth), while screenshot and action traffic between the runner and VM remains unthrottled.
To create local CPU and memory contention without disturbing the GUI, the container is capped at two CPUs, four background workers inside the VM alternate between 1--2\,s of compute and 0.3--1\,s of sleep, and a background memory-allocation process leaves roughly 0.7\,GB of free memory.
Throttling and contention begin immediately after task setup so initialization is unaffected, slowing network-heavy transitions such as web page loads and file downloads by several seconds and widening the variability of GUI update times.

\noindent{\bf OSWorld-SS.}
OSWorld-SS consists of 50 OSWorld tasks that require internet access, comprising 26 tasks from OSWorld-100 and 24 tasks from the offline split (19 training and 5 validation tasks for the GRU drafter).
Because every wait policy in Table~\ref{tab:wait} runs the same \EchoTree\ decoder, this overlap affects all compared policies equally.

\section{Additional Related Work}
\label{sec:app-related}
Beyond general-purpose decoding, some CUA-specific methods prune visual tokens~\cite{guipruner,abaskohi-etal-2026-revision}, compress KV caches~\cite{DBLP:journals/tmlr/HuangQDXW26,zhou-etal-2026-st}, or compile trajectories into reusable programs and plans~\cite{ChenHYY26,WinstonWMK26}, yet they either target only prefill or alter model outputs and agent policies.

\end{document}